\documentclass[lettersize,journal]{IEEEtran}
\usepackage{amsmath,amsfonts}
\usepackage{algorithmic}
\usepackage{algorithm}
\usepackage{array}
\usepackage[caption=false,font=normalsize,labelfont=sf,textfont=sf]{subfig}
\usepackage{textcomp}
\usepackage{stfloats}
\usepackage{url}
\usepackage{verbatim}
\usepackage{graphicx}
\usepackage{cite}
\usepackage{booktabs}
\usepackage{hyperref}

\newcommand{\projecttitle}{TAG-Edit3D}

\begin{document}

\title{\projecttitle: Learning Transferable Edit Directions with Adaptive Geometric Guidance for 3D Scene Editing}

\author{Guanzhi Ding,
        Nanjie Yao,
        Beizhen Zhao,
        Sicheng Yu,
        Qingsong Yan,
        Haofan Ren,
        Kaiyong Zhao,
        and Hao Wang%

\thanks{Guanzhi Ding, Nanjie Yao, Beizhen Zhao, Sicheng Yu, and Hao Wang are with The Hong Kong University of Science and Technology (Guangzhou), Guangzhou 511442, China (e-mail: gding637@connect.hkust-gz.edu.cn, nanjieyao@gmail.com, bzhao610@connect.hkust-gz.edu.cn, syu605@connect.hkust-gz.edu.cn, haowang@hkust-gz.edu.cn). (Guanzhi Ding and Nanjie Yao contributed equally to this work.)}%

\thanks{Qingsong Yan, Haofan Ren, and Kaiyong Zhao are with XGRIDS, Shenzhen, China (e-mail: qsyan@xgrids.com, haofan.ren@xgrids.com, kyzhao@xgrids.com).}%

\thanks{Corresponding author: Hao Wang (e-mail: haowang@hkust-gz.edu.cn).}%
}



\maketitle

\begin{abstract}
Single-reference text-guided 3D editing aims to apply an edit specified by one reference image across novel views while preserving scene geometry and unrelated content. 
Existing methods suffer from two failure modes: (1) incomplete edits in reference-unseen regions and (2) uncontrolled transfer of reference-specific appearance. These failures arise from the conflict between generative edit completion and geometry-consistent reference propagation.
We propose \projecttitle, a decoupled framework for single-reference 3D editing. 
First, the Cross-View Edit Direction LoRA learns a transferable edit residual from fused image--text guidance without edited target-view supervision. This enables edit completion in reference-unseen regions. 
Second, the Geometry-Aware Direction Guidance uses geometric support between reference and target views to adaptively modulate the learned residual. It strengthens reliable edit transfer while limiting unsupported changes.
Experiments on the diverse scenes and editing instructions demonstrate that \projecttitle~improves edit fidelity, structural preservation, and cross-view consistency over the existing methods. Our project page is \href{https://gz-ding.github.io/TAG-Edit3D-page/}{https://gz-ding.github.io/TAG-Edit3D-page/}.
\end{abstract}


\section{Introduction}

Text-guided 3D editing aims to modify a 3D object or scene according to a user prompt~\cite{wang2022clip,bao2023sine,zhuang2023dreameditor}. In the single-reference setting, an edited reference image is first generated from a source reference view according to the given prompt. Conditioned on this edited reference, the editing modeling must complete the intended change in novel views while preserving the geometry and unrelated content of the source scene.
This requires two distinct capabilities: generative edit completion in reference-unseen regions and reliable propagation of reference-specific appearance under geometric correspondence.

Recent methods have made substantial progress toward single-reference 3D editing. Optimization-based approaches~\cite{chen2024dge,wu2024gaussctrl,chen2024gaussianeditor,lee2025editsplat,chen2026fast} iteratively edit rendered views and optimize the underlying NeRF~\cite{mildenhall2020nerf} or 3D Gaussian Splatting representation~\cite{kerbl20233d,cheng2025reggs,yu2026robust}, improving consistency at the cost of slow, scene-specific optimization. More recent learning-based approaches~\cite{chen2026omni,wang2026geometry} enable faster feed-forward editing with video or multi-view generative priors, but typically require expensive paired source–edited multi-view training data.

Beyond their data requirements, existing learning-based methods formulate novel-view editing as a single reference-conditioned generation problem, entangling edit completion with reference-specific appearance transfer. This entanglement becomes increasingly problematic under large viewpoint changes, where newly revealed regions require edit completion while uncertain correspondences demand conservative reference propagation.

\begin{figure}[t]
    \centering
    \includegraphics[width=\columnwidth]{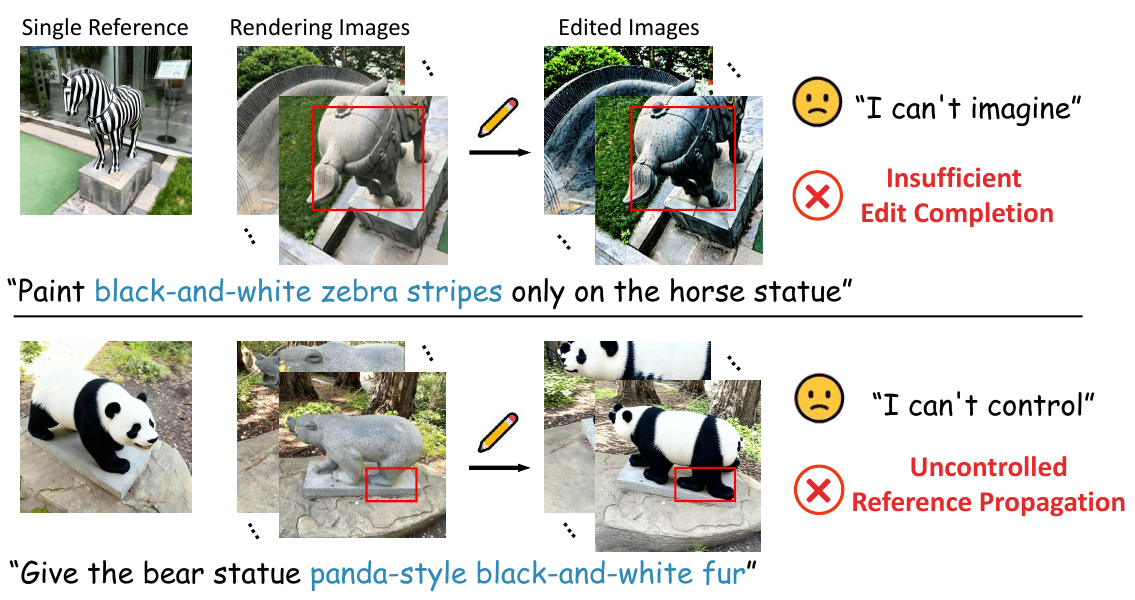}
    \caption{
    \textbf{Failure analysis and motivation.}
    As the viewpoint gap increases, existing methods often fail to complete edits in unseen regions or transfer reference-specific appearance without geometric support.
    }
    \label{fig:teaser}
\end{figure}

As illustrated in Fig.~\ref{fig:teaser}, this results in two failure modes: (1) \emph{insufficient edit completion}, where edits remain incomplete in newly revealed or occluded regions due to missing visual evidence, and (2) \emph{uncontrolled reference propagation}, where reference-specific appearance is transferred beyond reliable geometric support, causing misplaced details or structural distortion.

Specifically, the optimal editing strategy changes with viewpoint. Large viewpoint changes reveal regions that require edit completion while reducing the reliability of reference propagation. Existing methods, however, apply a largely view-agnostic edit mechanism to all regions. Consequently, stronger edits improve completion but introduce unsupported appearance, whereas weaker edits preserve structure but leave edits incomplete.

To address this trade-off, we propose \projecttitle, which decouples single-reference 3D editing into semantic edit completion and geometry-aware reference propagation. We first introduce Cross-View Edit Direction LoRA, which learns a transferable semantic edit instead of reconstructing unavailable edited target views. Without edited target-view supervision, training aligns the predicted edit direction with fused image--text guidance in a shared vision--language semantic space. This direction-level supervision disentangles edit semantics from reference-specific appearance, enabling the pretrained generative prior to complete edits in unseen or occluded regions. 
The learned LoRA residual preserves this edit direction while retaining the model's multi-view generation prior.

During inference, we introduce Geometry-Aware Direction Guidance to balance reference-guided editing with source-scene preservation. It estimates view-dependent geometric support between the edited reference and each target view using geometric cues. This support controls an asymmetric guidance strategy that spatially
modulates the edit residual, while a timestep-dependent schedule controls
LoRA activation. As a result, reference propagation is strengthened where correspondence is reliable, while its strength is limited where geometric support is weak.

Experiments on diverse scenes and editing instructions show that \projecttitle~improves edit fidelity, structure preservation, and cross-view consistency. The key contributions of this paper are summarized as follows:
\begin{itemize}
    \item 
    We formulate single-reference 3D editing as two decoupled objectives: semantic edit completion and geometry-aware reference propagation.
    Our analysis highlights the need to separate edit completion from view-dependent reference propagation.

    \item We propose Cross-View Edit Direction LoRA, which learns a view-transferable semantic edit residual by aligning predicted target-view changes with fused image–text edit directions, without requiring edited target-view ground truth.

    \item We propose Geometry-Aware Direction Guidance, which uses
    view-dependent geometric support to adaptively control the edit residual and
    employs a timestep-dependent schedule for LoRA activation, improving edit
    propagation in well-supported views while preserving structure in weakly
    supported views.
    
\end{itemize}

\section{Related Work}

\subsection{Text-Driven 3D Editing}

Early text-driven 3D editing methods transfer pretrained 2D
image-editing priors, such as InstructPix2Pix~\cite{
brooks2023instructpix2pix}, to explicit 3D representations
~\cite{park2024ed,zhuang2024tip,cheng2025graph}.
Instruct-NeRF2NeRF~\cite{haque2023instruct} introduces an iterative
render--edit--optimize pipeline for NeRF, while
GaussianEditor~\cite{chen2024gaussianeditor} extends this paradigm to
3D Gaussian Splatting~\cite{kerbl20233d}.
Later methods improve multi-view consistency through geometric
correspondence, depth-conditioned attention, and multi-view
fusion~\cite{chen2024dge,wu2024gaussctrl,lee2025editsplat,
zhu2026coreeditor,dong2023vica,wen2025intergsedit}, but still require repeated diffusion inference or
scene-specific optimization.
Other approaches explore generalizable editing without per-scene
retraining and interactive 3D scene editing through language-based
interfaces~\cite{fang2026editing,fang2024chat}. Recent approaches also exploit video and multi-view generative
priors~\cite{shi2024mvdream,liu2024syncdreamer,
edelstein2025sharp,yu2024viewcrafter} to propagate edits from sparse or single references
~\cite{chen2024generic,chen2026fast,bar2025editp23,
xue2026svgs,zhao2025tinker}.
Omni-3DEdit~\cite{chen2026omni} learns a one-pass editor from synthesized
paired multi-view data, while related methods improve pretrained editors
or jointly generate edited views and geometry
~\cite{wang2026geometry,zhu2026jointedit3d}.
Other feed-forward approaches directly predict edited 3D representations
or geometric deformation fields~\cite{liu2026edit3r,zhu2026vggt}.
Single-reference adaptation has also been explored for texture transfer
and personalized dynamic 3D editing~\cite{cao20263dot,he2025ctrl}.
In contrast, \projecttitle~explicitly separates unseen-view edit completion
from view-dependent reference propagation through fused image--text
directional supervision and geometry-aware denoising guidance.

\subsection{Directional Edit Supervision}
Directional objectives supervise relative semantic changes rather than
matching edited outputs to fixed targets.
StyleCLIP~\cite{patashnik2021styleclip} maps text-defined semantic
directions to manipulations in the latent and style spaces of StyleGAN.
Subsequent methods, including StyleGAN-NADA, DiffusionCLIP, and
CLIPstyler~\cite{gal2022stylegan,kim2022diffusionclip,
kwon2022clipstyler}, align source-to-output image changes with
source-to-target text changes in CLIP space, enabling semantic editing
without paired target images.
DDS~\cite{hertz2023delta} instead derives a relative editing signal from
the difference between source- and target-conditioned denoising
responses.
These formulations supervise the intended transformation while allowing
its exact appearance to vary across inputs.
Directional constraints have also been introduced into 3D
optimization.
NeRF-Art~\cite{wang2023nerf} employs a relative CLIP direction for
text-guided NeRF stylization, while
Blending-NeRF~\cite{song2023blending} combines global and
directional CLIP objectives for localized NeRF editing.
Across these settings, directional supervision is mainly used to
manipulate latent codes, adapt image generators, or optimize
scene-specific representations using predominantly text-defined
directions.
Unlike StyleGAN-NADA~\cite{gal2022stylegan} and
NeRF-Art~\cite{wang2023nerf}, which employ directional supervision
for 2D generator adaptation and scene-specific NeRF optimization,
respectively, our method learns a view-transferable edit residual
on a pretrained multi-view editor using fused image--text directions
from a single edited reference, without requiring edited target-view
supervision during Direction-LoRA training.

\begin{figure*}[t]
    \centering
    \includegraphics[width=\textwidth]{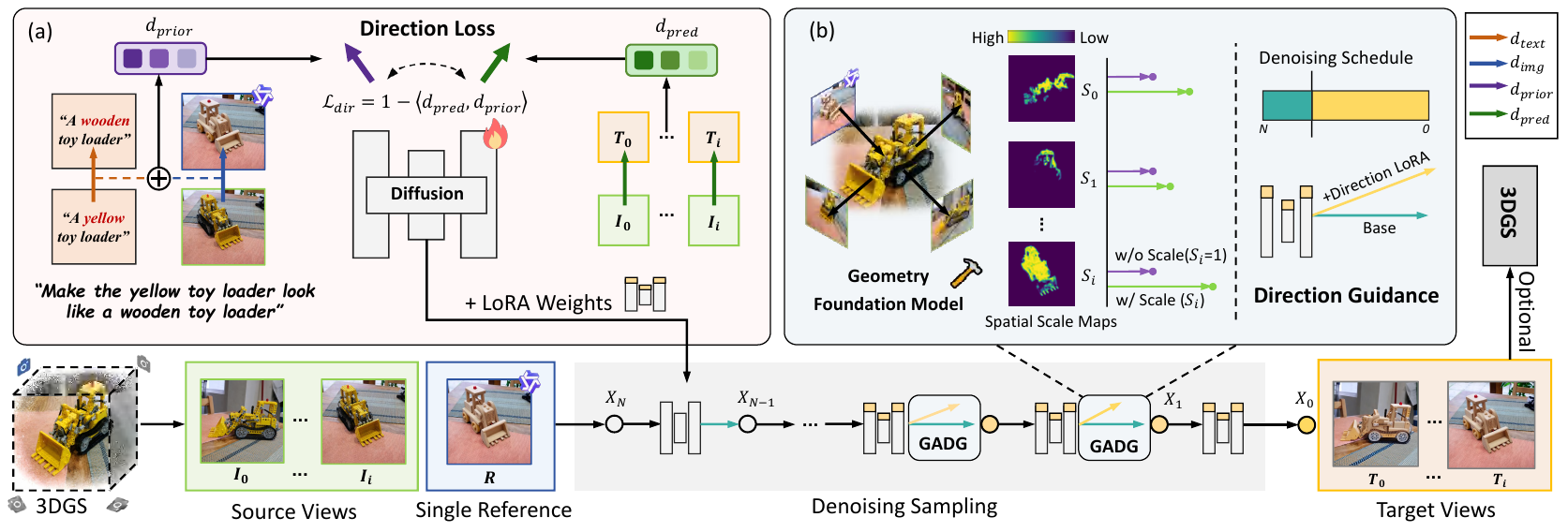}
    \caption{
    \textbf{Overview of the proposed \projecttitle{} framework.} 
    Given a set of source views and a user prompt, a pretrained image editing model~\cite{wu2025qwen} first generates a single edited reference, which \projecttitle~then propagates to the remaining target views. (a) Cross-View Edit Direction LoRA learns a view-transferable semantic edit residual by aligning target-view changes with a fused image–text edit direction, without requiring edited target-view ground truth. (b) Geometry-Aware Direction Guidance (GADG) estimates view-dependent geometric support and adaptively modulates the edit residual during denoising, strengthening reference propagation where geometric support is reliable while limiting its strength in weakly supported regions. Together, the two components improve edit completion in unseen regions and preserve cross-view structure.
}
    \label{fig:framework}
\end{figure*}

\begin{figure}[!t]
    \centering
    \includegraphics[width=\columnwidth]{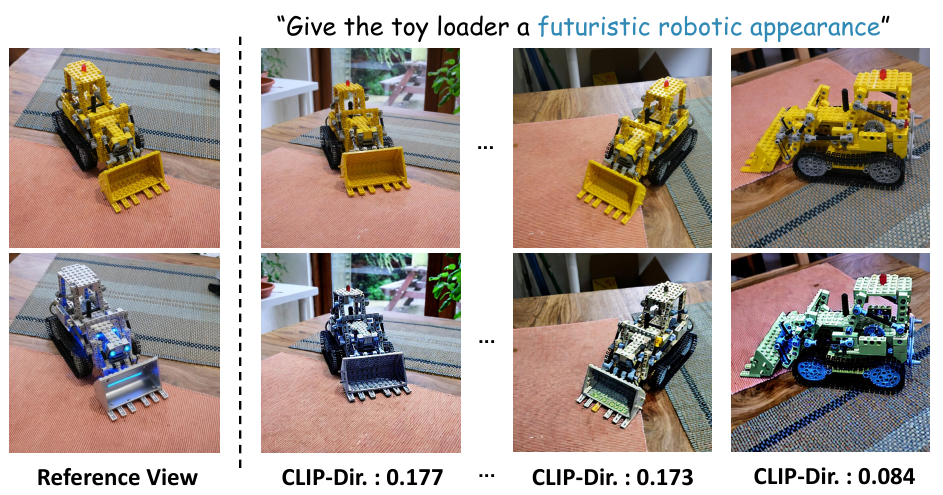}
    \caption{
    \textbf{Diagnostic case study on failure mechanism.}
    The edit becomes weaker as the target viewpoint moves farther from the reference, revealing insufficient edit completion in unseen regions. The red warning light appears inconsistently across views, indicating uncontrolled propagation of reference-specific edits.
    }
    \label{fig:toy_experiment}
\end{figure}

\section{Methodology}

\subsection{Key Intuition} 

\paragraph{Diagnostic Viewpoint-Sweep Case Study} We present a controlled viewpoint-sweep case study to illustrate the two failure modes. As shown in Fig.~\ref{fig:toy_experiment}, the edit becomes weaker as the viewpoint moves farther from the reference. The CLIP-Dir. score drops from 0.177 and 0.173 to 0.084, while several yellow regions remain unchanged. This illustrates that the baseline lacks sufficient generative ability to complete the edit in unseen regions. Meanwhile, even in nearby views, the red warning light on top of the loader appears inconsistently as the viewpoint changes. This indicates that the baseline cannot properly control the propagation strength of reference-specific edits. These observations motivate us to treat semantic edit completion and geometry-aware reference propagation as two complementary objectives.

\begin{figure}[!t]
    \centering
    \includegraphics[width=\columnwidth]{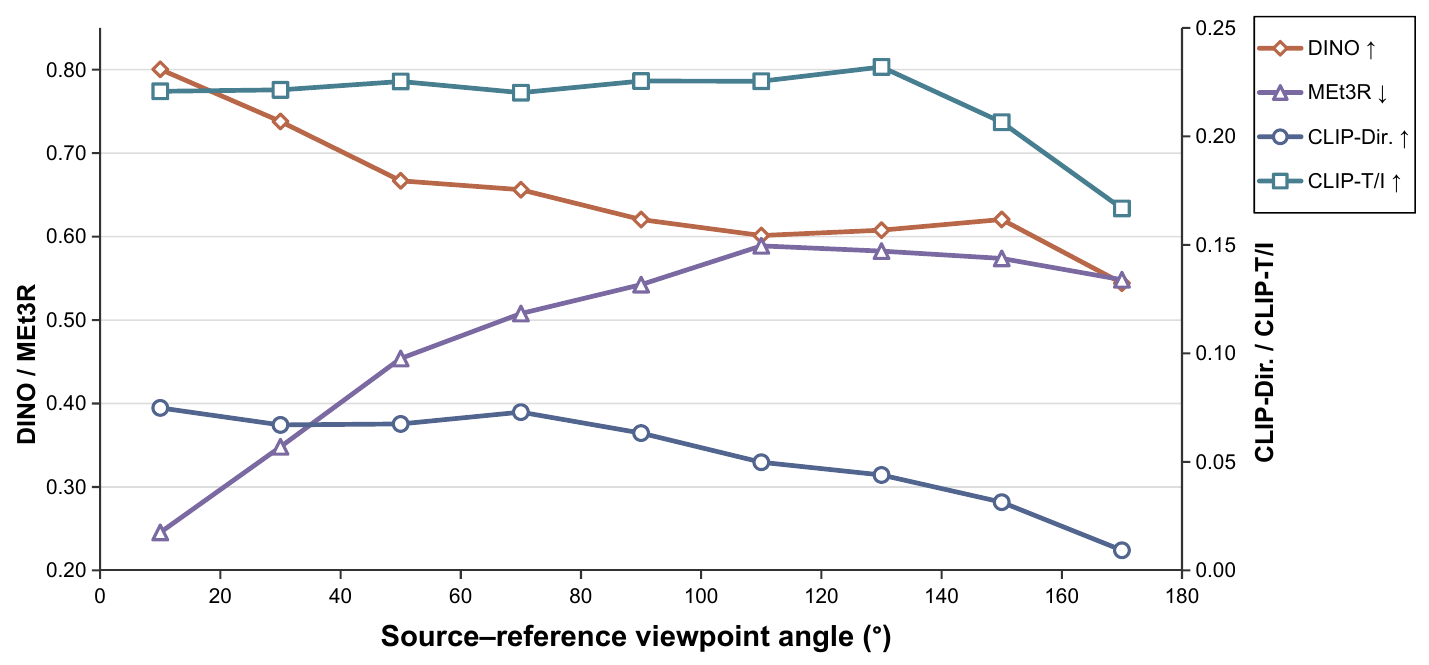}
    \caption{
    \textbf{Performance under increasing source--reference viewpoint angles.}
    DINO, CLIP-Dir., and CLIP-T/I are higher-is-better metrics, whereas MEt3R is lower-is-better. Performance generally degrades as the viewpoint gap increases, particularly at extreme angles.
    }
    \label{fig:viewpoint_angle_analysis}
\end{figure}

\paragraph{Viewpoint-Dependent Analysis}
To examine whether the above observations extend beyond a single case, we evaluate editing performance at different source--reference viewpoint angles on the full test set, using the same editing instructions, edited references, target views, and evaluation protocol as in our quantitative evaluation. Fig.~\ref{fig:viewpoint_angle_analysis} reports the corresponding semantic editing and multi-view consistency metrics. As the viewpoint gap increases, the edited reference provides progressively less direct visual evidence for the source view. CLIP-Dir. exhibits an approximately monotonic decline, indicating that the generated changes become less aligned with the intended semantic edit direction. In comparison, CLIP-T/I remains relatively stable across small and moderate viewpoint changes, but decreases noticeably for near-opposite viewpoints. This suggests that the output may still preserve broad target-text semantics at moderate angles, while the specific source-to-edited transformation becomes increasingly difficult to complete. The multi-view consistency metrics exhibit a similar degradation. DINO generally decreases as the viewpoint angle grows, whereas MEt3R increases substantially. These trends indicate that large viewpoint changes make it more difficult to preserve consistent appearance and structure across views. The degradation becomes particularly evident at extreme angles, where geometric overlap with the edited reference is limited. These metric trends support the diagnostic observations above. As the viewpoint gap grows, the need for generative edit completion increases, while the geometric support for direct reference transfer decreases. The two effects occur together and become stronger under the same change in viewpoint.

\paragraph{Intuition and Overview}  Based on the above observations, our key intuition is that single-reference 3D editing involves two complementary objectives: semantic edit completion and geometry-aware reference propagation. Edit completion determines whether the desired semantic change can be generated, especially in regions unseen from the reference. Reference propagation determines where and how strongly reference-specific appearance should affect each target view. As viewpoint gap increases, unseen regions require greater reliance on the generative prior, while weaker geometric overlap makes direct reference propagation less reliable. 

\projecttitle~addresses these objectives
with two complementary components. Cross-View Edit Direction LoRA learns a view-transferable semantic edit residual, improving edit completion in unseen regions. Geometry-Aware Direction Guidance modulates edited-reference guidance according to geometric support, strengthening reliable transfer while avoiding excessive propagation of unsupported details. Together, they address insufficient edit completion and uncontrolled reference propagation, respectively. The method overview of \projecttitle~is illustrated in Fig.~\ref{fig:framework}.

\subsection{Cross-View Edit Direction LoRA}

Following the above intuition, we first improve semantic edit completion in novel views. A single edited reference shows the expected change, but it does not supervise regions that are visible only from other cameras. Although the exact edited appearance varies across viewpoints, the underlying semantic transformation should remain view-consistent. We therefore formulate target-view editing as learning a transferable semantic change, rather than reconstructing an unavailable edited target image.

\paragraph{View-Transferable Direction Adaptation} 

We build our method on a pretrained Omni-3DEdit model. Specifically, for each adapted linear projection with weight $\mathcal{W}$, we add a low-rank branch:
\begin{equation}
\mathcal{W}' = \mathcal{W} + \Delta \mathcal{W}_{\mathrm{dir}},
\qquad
\Delta \mathcal{W}_{\mathrm{dir}}
=
\frac{\alpha_{\mathrm{L}}}{r_{\mathrm{L}}}
\mathcal{B}_{\mathrm{dir}}\mathcal{A}_{\mathrm{dir}},
\end{equation}
where $r_{\mathrm{L}}$ is the LoRA rank and $\alpha_{\mathrm{L}}$ controls its scale. The matrices $\mathcal{A}_{\mathrm{dir}}$ and
$\mathcal{B}_{\mathrm{dir}}$ denote the trainable down- and
up-projections, respectively. The diffusion backbone~\cite{zhou2025stable}, adapters~\cite{chen2026omni}, the VAE, and the vision-language encoder remain frozen~\cite{radford2021learning}. We optimize only $\mathcal{A}_{\mathrm{dir}}$ and $\mathcal{B}_{\mathrm{dir}}$ during model training. 

In practice, to preserve the source-view geometry and prevent the learned edit direction from altering source features, we disable the new branch for source-image tokens. This biased activation encourages the low-rank branch to encode the transformation required by novel views, rather than modifying the source-scene representation or memorizing the reference appearance.

\paragraph{Direction Supervision without Target-View GT}
A single edited reference specifies the desired change from only one camera. It therefore provides no direct supervision for regions visible only in novel views. To address this issue, we supervise the semantic change induced by the edit, rather than the exact appearance of an edited target image. This converts the missing-GT problem into a direction-alignment problem in a shared vision--language space.

Formally, let $r$ denote the reference view and let $i \in \mathcal{V}_{\mathrm{tgt}}$ denote a target view, where $\mathcal{V}_{\mathrm{tgt}}$ is the set of target views. We use $I_r^{\mathrm{src}}$ and $I_r^{\mathrm{edit}}$ to denote the source and edited reference images, respectively. Only the source-state image $I_i^{\mathrm{src}}$ is available for target view $i$. The corresponding source and edited text descriptions are denoted by $t^{\mathrm{src}}$ and $t^{\mathrm{edit}}$. We use frozen image and text encoders, $\mathcal{E}_I$ and $\mathcal{E}_T$, which map their inputs into a shared feature space $\mathbb{R}^{D}$. For a nonzero vector $\mathbf{x}$, we define $\mathcal{N}(\mathbf{x})=\mathbf{x}/\|\mathbf{x}\|_2$ as normalization function. The reference images and text descriptions define two complementary edit directions:
\[
\begin{aligned}
d_{\mathrm{img}}
&=
\mathcal{N}\!\left(
\mathcal{E}_I(I_r^{\mathrm{edit}})
-
\mathcal{E}_I(I_r^{\mathrm{src}})
\right),\\
d_{\mathrm{text}}
&=
\mathcal{N}\!\left(
\mathcal{E}_T(t^{\mathrm{edit}})
-
\mathcal{E}_T(t^{\mathrm{src}})
\right).
\end{aligned}
\]
The image direction captures the instance-specific appearance of the reference edit, but may contain reference-view bias. In contrast, the text direction provides a more view-robust semantic cue, but contains fewer visual details. We combine their strengths into a shared edit prior:
\begin{equation}
d_{\mathrm{prior}}
=
\mathcal{N}\!\left(
\beta d_{\mathrm{img}}
+
(1-\beta)d_{\mathrm{text}}
\right),
\end{equation}
where $\beta\in[0,1]$ controls the contribution of two directions.

At each training iteration, we sample a diffusion timestep, predict the clean multi-view latent, and decode one sampled target view as $\hat I_i^{\mathrm{edit}}$. Its predicted semantic change relative to the unedited target image is
\begin{equation}
d_{\mathrm{pred}}^{i}
=
\mathcal{N}\!\left(
\mathcal{E}_I(\hat I_i^{\mathrm{edit}})
-
\mathcal{E}_I(I_i^{\mathrm{src}})
\right).
\end{equation}
Although edited appearance may vary across viewpoints, its semantic displacement should remain consistent with shared edit prior. We therefore optimize Direction LoRA using
\begin{equation}
\mathcal{L}_{\mathrm{dir}}
=
\mathbb{E}_{i\sim p_{\mathrm{tgt}}}
\left[
1-
\left\langle
d_{\mathrm{pred}}^{i},
d_{\mathrm{prior}}
\right\rangle
\right],
\end{equation}
where $p_{\mathrm{tgt}}$ is the target-view sampling distribution and $\langle\cdot,\cdot\rangle$ denotes the Euclidean inner product. Since both directions are normalized, their inner product is equivalent to cosine similarity.

\begin{figure}[!t]
    \centering
    \includegraphics[width=\columnwidth]{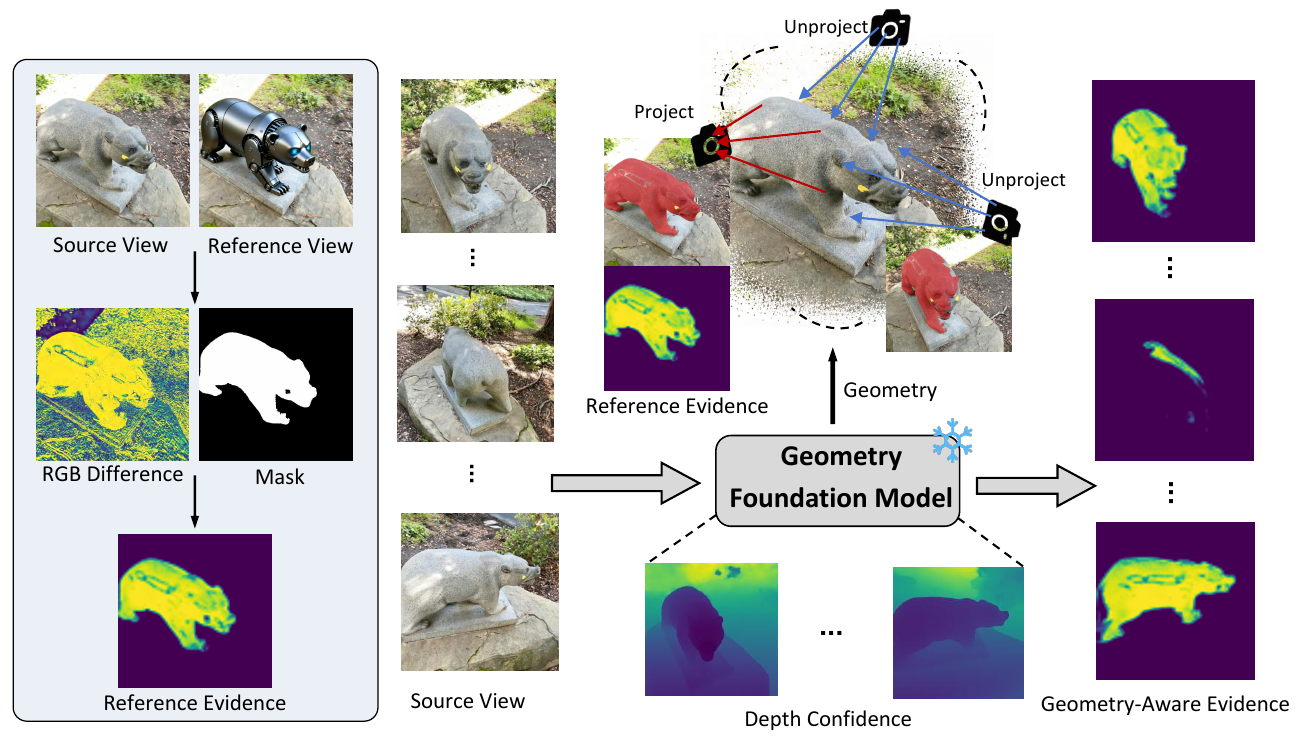}
    \caption{
    \textbf{Construction of geometry evidence.}
    The reference edit region is projected into each target view
    using estimated depth and camera geometry. Visibility cues are
    then combined to determine the view-specific guidance strength.
    }
    \label{fig:view_condition}
\end{figure}

In practice, we set $\beta=0.75$ by default, which places more emphasis on the concrete reference edit while retaining the view-robust semantics provided by text. The loss requires only $I_i^{\mathrm{src}}$ and does not use an edited target-view counterpart. Instead of prescribing a single target appearance, it constrains the generated view to move along the intended semantic direction. Direction LoRA thus learns a view-transferable edit residual, while the frozen generative prior determines how this transformation should be instantiated in occluded or unseen regions.

\subsection{Geometry-Aware Direction Guidance}

Direction LoRA improves how the semantic edit is completed across novel views, but it does not specify where the reference edit is geometrically valid in a target view. Applying uniformly strong guidance may therefore place reference-specific details at incorrect locations. Moreover, the reliability of reference information changes spatially: visible correspondences provide direct edit evidence, whereas occluded or newly revealed regions must rely more on the source structure and generative prior. We use a pretrained geometry foundation model~\cite{wang2025vggt} to estimate per-view depth maps and camera parameters from the source views, and construct a dense geometry field for each target view.
The field measures the local support for transferring the reference edit and controls its influence during sampling.

\begin{table*}[t]
\centering

\caption{
\textbf{Quantitative comparison} with state-of-the-art text-driven 3D editing methods. The best results are highlighted in \textbf{bold}. ``$\uparrow$'' indicates higher is better, while ``$\downarrow$'' indicates lower is better.
}
\label{tab:quantitative_comparison}

\small
\setlength{\tabcolsep}{5.5pt}
\renewcommand{\arraystretch}{1.15}

\begin{tabular*}{\textwidth}{
@{\extracolsep{\fill}}llccccc@{}
}
\toprule
\textbf{Method}
& \textbf{Venue}
& \textbf{CLIP-T/I}$\uparrow$
& \textbf{CLIP-Dir.}$\uparrow$
& \textbf{DINO}$\uparrow$
& \textbf{MEt3R}$\downarrow$
& \textbf{Gemini}$\uparrow$ \\
\midrule

\multicolumn{7}{l}{\textit{Optimization-based methods}} \\

DGE~\cite{chen2024dge}
& ECCV 2024
& 0.228
& 0.067
& {0.720}
& 0.357
& 3.17 \\

GaussCtrl~\cite{wu2024gaussctrl}
& ECCV 2024
& 0.232
& 0.078
& 0.709
& {0.333}
& 2.93 \\

GaussianEditor~\cite{chen2024gaussianeditor}
& CVPR 2024
& 0.232
& 0.084
& 0.707
& 0.362
& 2.47 \\

EditSplat~\cite{lee2025editsplat}
& CVPR 2025
& 0.219
& 0.060
& 0.703
& 0.338
& 2.93 \\

ViP3DE~\cite{chen2026fast}
& AAAI 2026
& 0.218
& 0.071
& 0.654
& 0.374
& 2.53 \\

\midrule
\multicolumn{7}{l}{\textit{Learning-based methods}} \\

Omni-3DEdit~\cite{chen2026omni}
& CVPR 2026
& 0.221
& 0.075
& 0.698
& 0.395
& 2.53 \\

RL3DEdit~\cite{wang2026geometry}
& ECCV 2026
& {0.254}
& {0.183}
& 0.719
& 0.369
& {3.90}\\

\midrule

\textbf{\projecttitle~(Ours)}
& \textbf{--}
& \textbf{0.261}
& \textbf{0.196}
& \textbf{0.763}
& \textbf{0.332}
& \textbf{4.53} \\

\bottomrule
\end{tabular*}

\end{table*}

\paragraph{Geometry Evidence Construction}
Let $u\in\Omega_r$ denote a pixel in the reference image domain $\Omega_r$. We assume that RGB values are normalized to $[0,1]$. The appearance change at $u$ is measured by
\begin{equation}
\Delta_r(u)
=
\frac{
\left\|
I_r^{\mathrm{edit}}(u)
-
I_r^{\mathrm{src}}(u)
\right\|_2
}{\sqrt{3}},
\end{equation}
where the factor $\sqrt{3}$ normalizes the maximum RGB distance to one. We convert this magnitude into a soft edit response:
\begin{equation}
R_r(u)
=
\operatorname{clip}
\left(
\frac{\Delta_r(u)}{\tau_{\Delta}},
0,1
\right),
\end{equation}
where $\tau_{\Delta}>0$ controls the response sensitivity and
$\operatorname{clip}(x,0,1)=\min(1,\max(0,x))$.
A soft response retains weak but meaningful appearance changes that may
be removed by a hard threshold.
To suppress unrelated changes, we obtain the reference-view object mask
$O_r:\Omega_r\rightarrow[0,1]$ using
LangSAM~\cite{liu2024grounding,kirillov2023segment}, and define
\begin{equation}
E_r(u)=R_r(u)O_r(u).
\end{equation}

We transfer $E_r$ to target view $i$ using
\begin{equation}
Q_i
=
\mathcal{T}_{r\rightarrow i}
\left(
E_r;
Z_r,Z_i,\mathcal{C}_r,\mathcal{C}_i
\right),
\end{equation}
where $Z_v$ and $\mathcal{C}_v$ denote the estimated depth map and
camera parameters of view $v$, respectively. The transport operator $\mathcal{T}_{r\rightarrow i}$ unprojects each target pixel using $Z_i$, transforms the resulting 3D point into the reference camera, and samples $E_r$ at its projected reference location. A correspondence is accepted only if it lies inside both image domains, has positive depth, and satisfies a depth-consistency test with $Z_r$. These checks remove invalid and occluded correspondences.

Let $\bar Q_i$ denote $Q_i$ resized to the target latent resolution. We combine it with $O_i^{3D}$, a target-view object support rendered from the source 3D representation:
\begin{equation}
\Pi_i(p) = \operatorname{clip}\left(\bar Q_i(p)O_i^{3D}(p),0,1\right),
\end{equation}
where $p\in\Omega_i^{L}$ denotes a location in the target latent grid. The product requires agreement between the transferred reference edit and the target-view object geometry. Hence, a large $\Pi_i(p)$ indicates reliable local support for reference propagation. Importantly, $\Pi_i$ is not used as a hard edit mask. Instead, it represents continuous geometric evidence indicating how strongly the reference-derived edit should be trusted at each target location. The construction of geometry evidence is illustrated in
Fig.~\ref{fig:view_condition}.

\paragraph{Support-Adaptive Direction Guidance}
We map the geometry field to a spatial guidance scale:
\begin{equation}
S_i(p)=1+(s_{\max}-1)\Pi_i(p),
\end{equation}
where $s_{\max}$ is the guidance scale. We use $s_{\max}=2$ by default. As illustrated in Fig.~\ref{fig:framework}(b), the spatial guidance scale adaptively modulates the edit residual according to local geometric support, retaining the unit scale in unsupported regions while strengthening guidance in well-supported regions.

Specifically, inspired by works related to classifier-free guidance~\cite{ho2022classifier, song2026taming, li2026craft}, we use an asymmetric conditional–unconditional formulation. The two branches have different roles. The unconditional branch provides a stable prediction of the source scene. We therefore use the frozen editor and disable Direction LoRA in this branch. The conditional branch provides the edit signal. It takes the edited reference as input and activates Direction LoRA according to the denoising schedule. We call this design asymmetric because Direction LoRA is enabled only in the conditional branch. As a result, the difference between the two branches mainly represents the edit-related change. The geometry scale can then control this change without modifying the base prediction.

\begin{equation}
D_i^k(p)
=
D_{u,i}^{0,k}(p)
+
S_i(p)
\left[
D_{e,i}^{\gamma_{\mathrm{dir}}(k),k}(p)
-
D_{u,i}^{0,k}(p)
\right],
\label{eq:gadg}
\end{equation}

where $D_{u,i}^{0,k}$ is the unconditional prediction with Direction LoRA disabled, and
$D_{e,i}^{\gamma_{\mathrm{dir}}(k),k}$ is the edited-reference conditional prediction. The function
$\gamma_{\mathrm{dir}}(k)\in[0,1]$ controls the activation strength of Direction LoRA at step $k$. 


Importantly, $S_i$ scales only the conditional--unconditional residual. Thus, geometric evidence directly controls the edit-related change, while the frozen unconditional prediction remains unchanged. Regions with strong geometric support receive stronger edit guidance. Regions with weak support remain closer to the source-scene structure. 

Therefore, geometry determines \emph{where} the learned direction should be strengthened, while the denoising schedule determines \emph{when} it should be introduced. We set $\gamma_{\mathrm{dir}}(k)=0$ during the early high-noise steps and activate it during the later low-noise steps. The base multi-view editor first establishes the target-view layout, after which Direction LoRA adds the desired semantic change. This schedule reduces structural drift while improving edit completion. The geometry fields are computed once before sampling, and each step requires only one conditional and one unconditional prediction.

\begin{figure*}[!t]
    \centering
    \includegraphics[width=\textwidth]{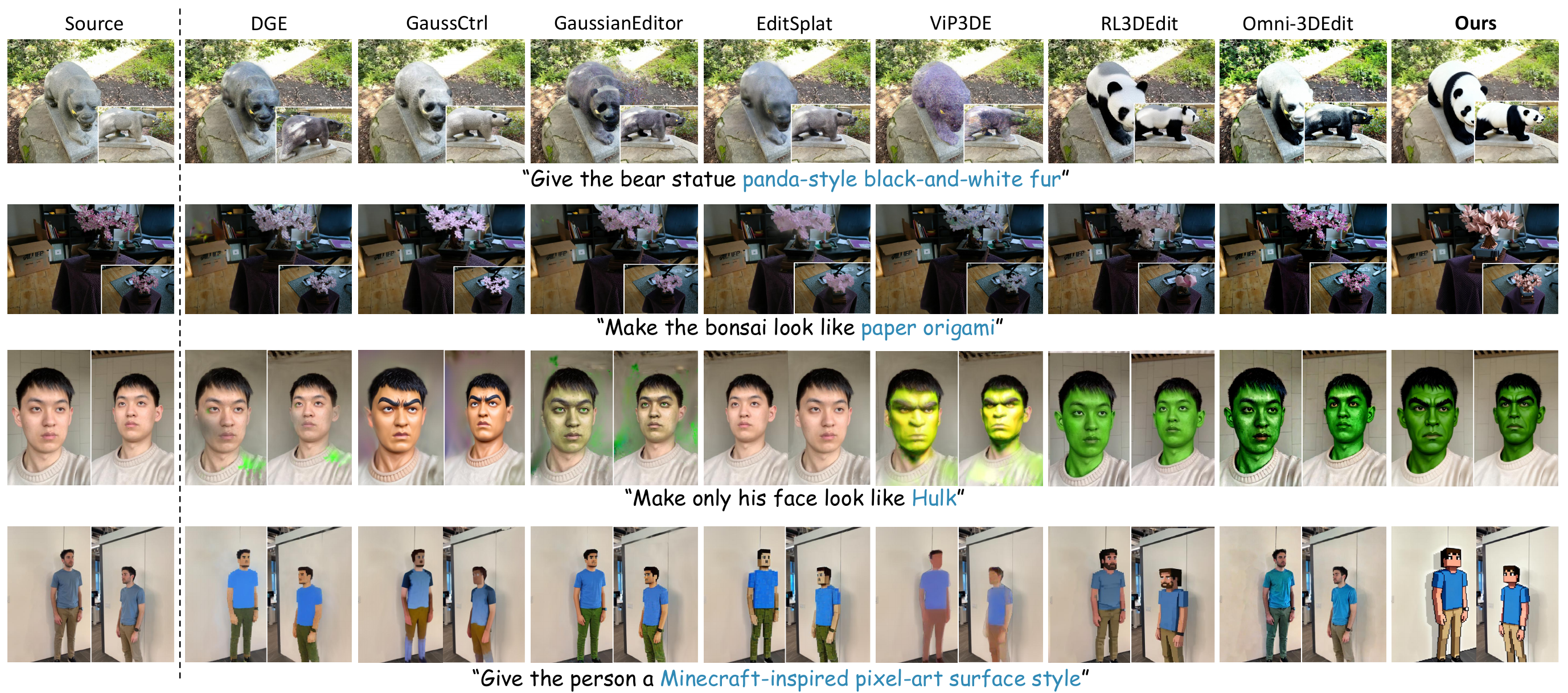}
    \caption{
    \textbf{Qualitative comparison} with state-of-the-art 3D editing methods. Given a single edited reference view, \projecttitle~achieves more complete edits across target viewpoints while preserving the original scene structure and multi-view consistency. Please \textbf{zoom in}~\includegraphics[width=0.015\textwidth]{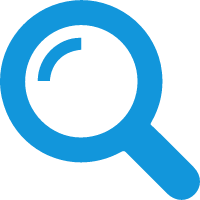}~for a detailed view.
    }
    \label{fig:qualitative_comparison}
\end{figure*}

\section{Experiments}

\subsection{Experiment Setup}

\paragraph{Datasets} We follow Omni-3DEdit~\cite{chen2026omni} to construct the training data for our framework using CO3Dv2~\cite{reizenstein2021common}. To evaluate editing performance, we follow the setting of EditSplat~\cite{lee2025editsplat} and use four scenes from IN2N~\cite{haque2023instruct}, four scenes from Mip-NeRF360~\cite{barron2022mip}, and two scenes from
BlendedMVS~\cite{yao2020blendedmvs} for both qualitative and quantitative evaluations. Further details on training data construction, test data,
implementation settings, and evaluation protocols are provided
in the Supplementary Material. In addition, to assess generalization ability of \projecttitle, we conduct qualitative editing evaluations on additional images collected from Internet.

\begin{figure}[!t]
    \centering
    \includegraphics[width=\columnwidth]{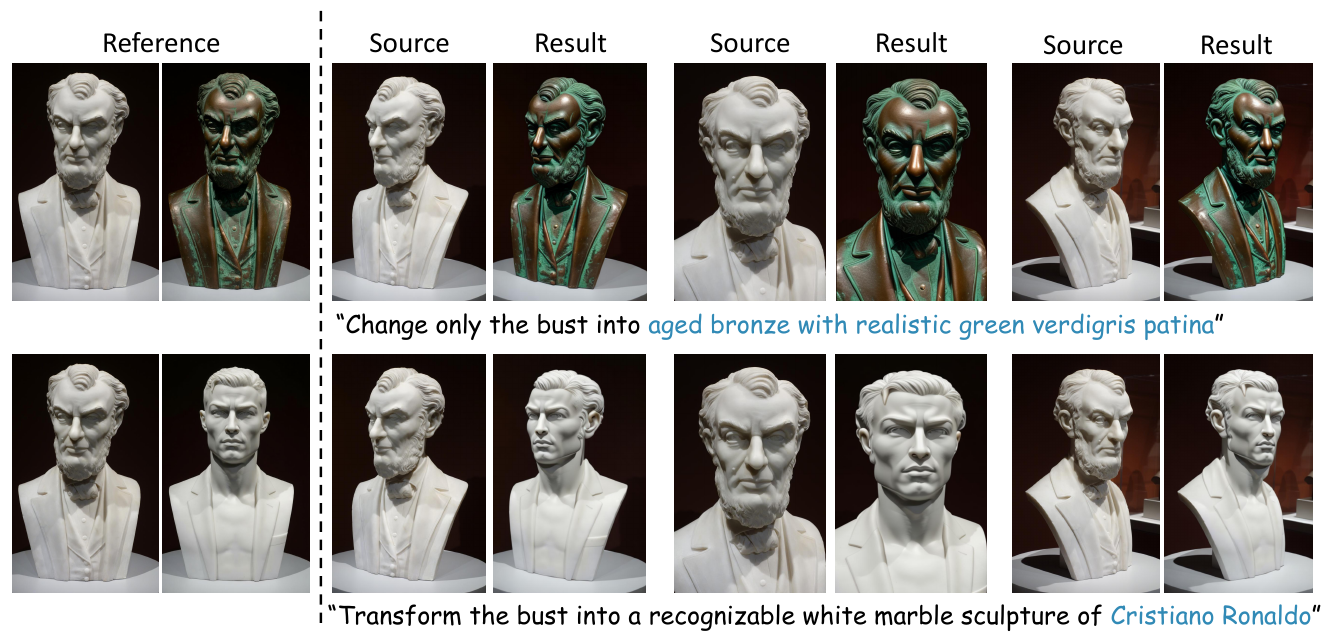}
    \caption{
    \textbf{Qualitative results on Internet-collected scenes.}
     Given multiple source views and a single edited reference view, \projecttitle~generalizes to in-the-wild inputs and faithfully achieves both geometry- and appearance-level edits across novel viewpoints, while preserving unedited scene content and ensuring multi-view consistency. \textbf{Zoom in}~\includegraphics[width=0.015\textwidth]{Figures/icon/fangdajing.png}~for a detailed view.
    }
    \label{fig:internet_generalization}
\end{figure}

\begin{figure*}[!t]
    \centering
    \includegraphics[width=\textwidth]{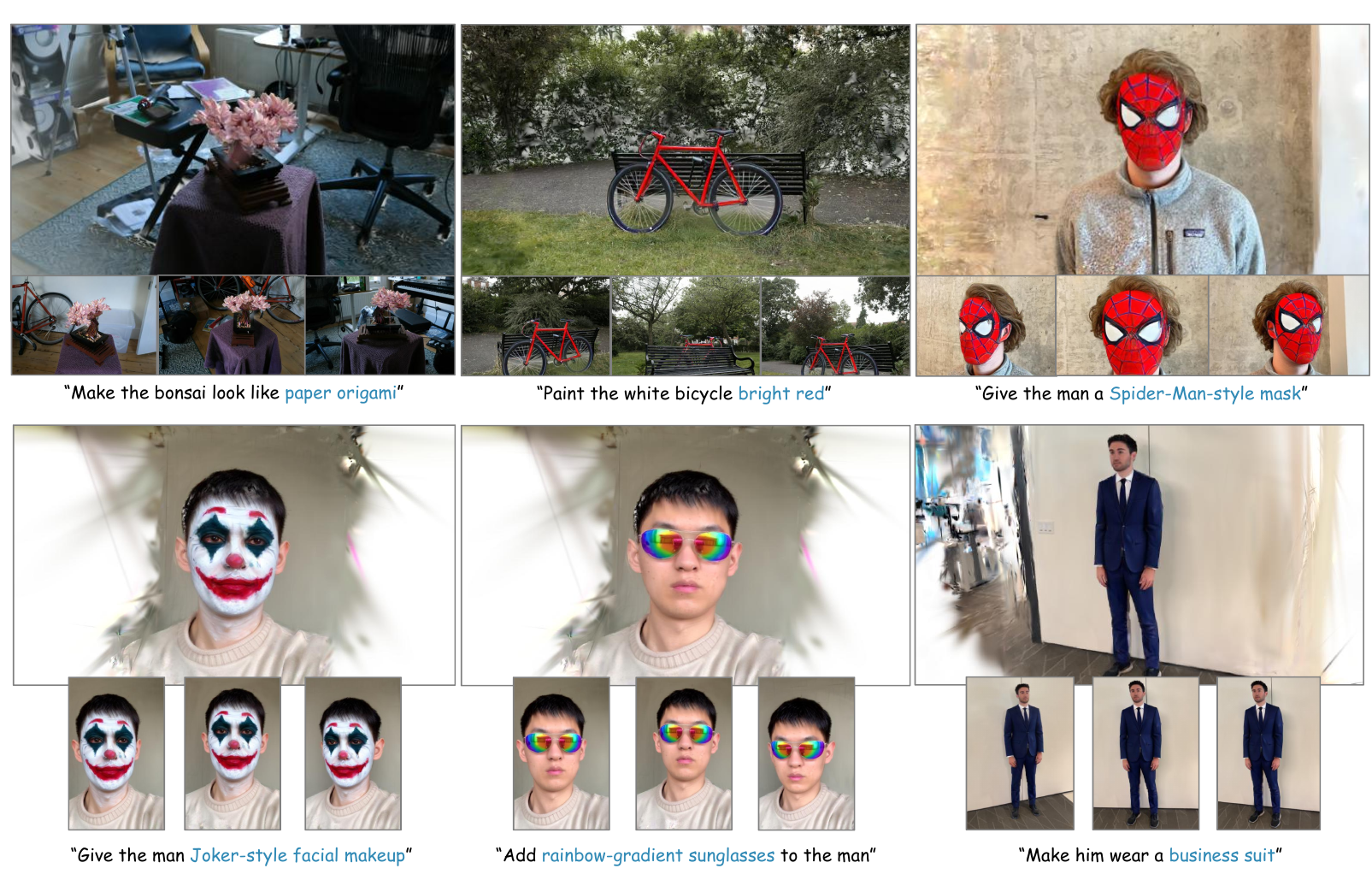}
    \caption{
    \textbf{Qualitative results of edited 3DGS optimization.}
    The original source 3DGS is optimized using the multi-view
    edited outputs generated by \projecttitle.
    For each task, the large image shows a representative rendering,
    while the three smaller images show novel-view renderings
    of the optimized 3DGS. Please \textbf{zoom in}~\includegraphics[width=0.015\textwidth]{Figures/icon/fangdajing.png}~for a detailed view.
    }
    \label{fig:3dgs_results}
\end{figure*}

\paragraph{Evaluation Metrics} We follow the evaluation protocol adopted in prior works~\cite{chen2026omni, wu2024gaussctrl} and report the editing CLIP text-image score (\textbf{CLIP-T/I}), CLIP Directional score (\textbf{CLIP-Dir.})~\cite{radford2021learning}, and the mLLM-based \textbf{Gemini score}~\cite{team2023gemini}. To further assess multi-view consistency of the edited results, we also include \textbf{DINO}~\cite{oquab2024dinov2} and \textbf{MEt3R}~\cite{asim2025met3r}, following Tinker~\cite{zhao2025tinker} and CoreEditor~\cite{zhu2026coreeditor}, respectively, for a more comprehensive evaluation of edit quality and cross-view consistency. 

\paragraph{Baselines} To evaluate the performance of \projecttitle, we compare \projecttitle~with state-of-the-art text-driven 3D editing methods. Specifically, we consider representative optimization-based methods, including \textbf{DGE}~\cite{chen2024dge}, \textbf{GaussianEditor}~\cite{chen2024gaussianeditor}, \textbf{GaussCtrl}~\cite{wu2024gaussctrl}, and \textbf{EditSplat}~\cite{lee2025editsplat}, \textbf{ViP3DE}~\cite{chen2026fast}  and recent learning-based methods, including \textbf{Omni-3DEdit}~\cite{chen2026omni} and \textbf{RL3DEdit}~\cite{wang2026geometry}.

\subsection{Evaluation}
\paragraph{Quantitative evaluation} As shown in Table~\ref{tab:quantitative_comparison}, \projecttitle~achieves the best performance across all editing quality and multi-view consistency metrics. It obtains CLIP-T/I and CLIP-Dir. scores of 0.261 and 0.196, respectively. Compared with the strongest learning-based baseline, RL3DEdit, these scores improve by 0.007 and 0.013, respectively. This result indicates better alignment with the target text and editing direction. \projecttitle~also achieves the highest Gemini score of 4.53, exceeding RL3DEdit by 0.63. For multi-view consistency, \projecttitle~reaches a DINO score of 0.763 and a MEt3R score of 0.332. Both results outperform all competing methods, showing edits remain coherent across different viewpoints. The simultaneous improvements indicate that \projecttitle~strengthens the intended edit while preserving structural coherence across viewpoints. These results validate the effectiveness of separately improving semantic edit completion and controlling view-dependent reference propagation.


\paragraph{Qualitative evaluation}
Fig.~\ref{fig:qualitative_comparison} shows that existing methods often suffer from weak edit completion, excessive changes, or poor spatial control. For the panda-style edit, several baselines produce incomplete color changes or distort the original statue, while our method generates clear black-and-white fur and preserves the pose across views. For the origami bonsai, our result better captures the paper-like appearance without changing the surrounding scene. In the Hulk example, some methods modify the full body or introduce color leakage, whereas our method confines the edit to the face as requested. For the Minecraft-style edit, most baselines mainly recolor the clothes or produce inconsistent shapes. Our method instead creates a clear pixel-art surface over the person while maintaining the original body structure and background. These results demonstrate stronger instruction alignment, better local control, and more consistent editing across viewpoints. Fig.~\ref{fig:internet_generalization} further demonstrates the
applicability of \projecttitle~to additional Internet-collected scenes.

To examine whether the multi-view outputs generated by \projecttitle{} can be consolidated into an explicit edited 3D representation, we initialize from the original source 3D Gaussian Splatting representation~\cite{kerbl20233d} and further optimize it using the generated edited views. Fig.~\ref{fig:3dgs_results} shows novel-view renderings of the resulting edited 3DGS for representative editing tasks, including material change, color editing, localized facial appearance editing, and clothing replacement, among others. The optimized 3DGS consistently preserves the intended edits across novel viewpoints. Meanwhile, the original scene structure and subject geometry are largely retained. These results demonstrate that the multi-view outputs of \projecttitle{} provide sufficiently consistent supervision for transferring the intended appearance changes to an existing 3DGS representation.

\subsection{Ablation Studies}

\begin{table}[t]
\centering

\caption{
\textbf{Ablation study} of the proposed components
and guidance design.
The best results are highlighted in \textbf{bold}.
``$\uparrow$'' indicates higher is better, while
``$\downarrow$'' indicates lower is better.
}
\label{tab:ablation_study}

\setlength{\tabcolsep}{2.5pt}
\renewcommand{\arraystretch}{1.15}

\resizebox{\columnwidth}{!}{%
\begin{tabular}{@{}lccccc@{}}
\toprule
\textbf{Variant}
& \textbf{CLIP-T/I}$\uparrow$
& \textbf{CLIP-Dir.}$\uparrow$
& \textbf{DINO}$\uparrow$
& \textbf{MEt3R}$\downarrow$
& \textbf{Gemini}$\uparrow$ \\
\midrule

Baseline
& 0.221
& 0.075
& 0.698
& 0.395
& 2.53 \\

w/ Geometry Scaling (w/o LoRA)
& 0.224
& 0.092
& 0.687
& 0.387
& 2.60 \\

w/ Direction LoRA
& 0.253
& 0.185
& 0.748
& 0.345
& 4.23 \\

w/ LoRA + Asymmetric Arch.
& 0.259
& 0.189
& 0.756
& 0.342
& 4.33 \\

\midrule

Full Pipeline
& \textbf{0.261}
& \textbf{0.196}
& \textbf{0.763}
& \textbf{0.332}
& \textbf{4.53} \\

\bottomrule
\end{tabular}%
}

\end{table}

Table~\ref{tab:ablation_study} evaluates the contribution of each proposed component, while Table~\ref{tab:hyperparameter_sensitivity} analyzes the sensitivity of our method to key hyperparameters. Adding Cross-View Edit Direction LoRA substantially improves all metrics over the baseline. Direction Guidance further improves semantic alignment and multi-view consistency, leading to the best overall performance. These results verify that edit completion and view-dependent propagation control are both important for single-reference 3D editing. The hyperparameter sensitivity analysis further supports our default settings of the guidance scale, direction fusion weight, and LoRA activation schedule.

\paragraph{Effectiveness of Direction LoRA}
Adding Cross-View Edit Direction LoRA (\emph{w/ Direction LoRA}) improves CLIP-T/I from 0.221 to 0.253 and CLIP-Dir. from 0.075 to 0.185. The large gain in CLIP-Dir. shows that the predicted changes better follow the desired edit direction. It also increases the Gemini score from 2.53 to 4.23, indicating stronger edit completion and semantic fidelity. Moreover, DINO improves from 0.698 to 0.748, while MEt3R decreases from 0.395 to 0.345. This suggests that direction-level supervision improves unseen-view editing without harming cross-view structure. The results confirm that paired target-view GT is not required to learn effective edit completion.

\paragraph{Effectiveness of Direction Guidance}
Compared with the \emph{w/ Direction LoRA} variant, the full pipeline with Geometry-Aware Direction Guidance further improves CLIP-T/I from 0.253 to 0.261 and CLIP-Dir. from 0.185 to 0.196. It also raises DINO from 0.748 to 0.763 and reduces MEt3R from 0.345 to 0.332. These gains show that view-specific guidance better preserves the target-view geometry while propagating the reference edit. The Gemini score further increases from 4.23 to 4.53, which indicates more complete and accurate edits. These results demonstrate that Geometry-Aware Direction Guidance complements Direction LoRA by adapting the strength of reference information according to geometric support.

To further analyze the guidance design, the \emph{w/ Geometry Scaling (w/o LoRA)} variant removes Direction LoRA while retaining geometry-aware scaling. Since there is no Direction-LoRA branch for conditional-only activation, this variant applies the geometry scale to the standard conditional--unconditional guidance residual of the frozen baseline. It obtains only minor improvements in CLIP-T/I, CLIP-Dir., and Gemini over the baseline, while its DINO score decreases from 0.698 to 0.687. These results show that geometric scaling alone cannot provide the transferable semantic edit residual required for reliable edit completion. This motivates our asymmetric guidance design, which activates Direction LoRA only in the conditional branch to incorporate the learned edit direction into the guidance residual.

The \emph{w/ LoRA + Asymmetric Arch.} variant retains Direction LoRA and the asymmetric conditional--unconditional architecture but removes the spatial geometry modulation by setting $S_i(p)=1$ for all target locations. Compared with the \emph{w/ Direction LoRA} variant, it further improves CLIP-Dir. from 0.185 to 0.189 and reduces MEt3R from 0.345 to 0.342. Restoring geometry-aware scaling further improves all metrics, particularly reducing MEt3R from 0.342 to 0.332 and increasing Gemini from 4.33 to 4.53. This confirms that geometric support helps determine where the conditional edit residual should be strengthened, improving both edit fidelity and cross-view consistency.

\begin{figure}[!t]
    \centering
    \includegraphics[width=\columnwidth]{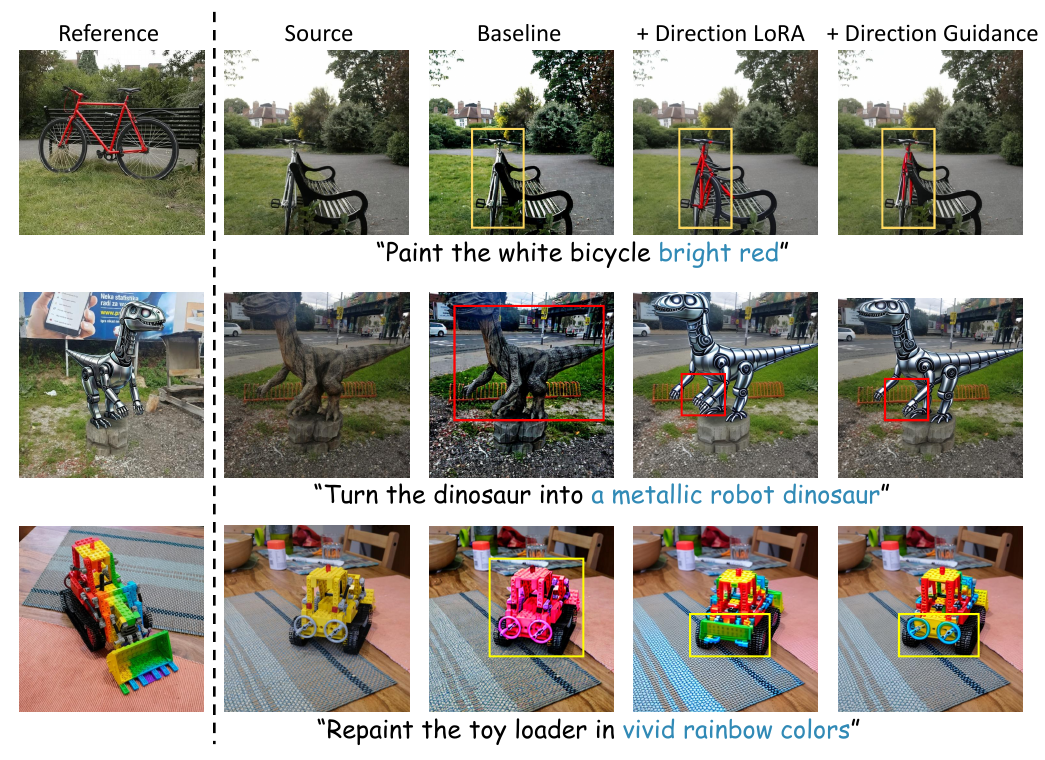}
    \caption{
    \textbf{Visual ablation on proposed components.} Cross-View Edit Direction LoRA improves edit completion across target views, while Geometry-Aware Direction Guidance further controls edit propagation and preserves the target-view structure. \textbf{Zoom in}~\includegraphics[width=0.015\textwidth]{Figures/icon/fangdajing.png}~for a detailed view.
    }
    \label{fig:visual_ablation}
\end{figure}

\paragraph{Visual Ablation} Fig.~\ref{fig:visual_ablation} shows that baseline often transfers only partial appearance changes and fails to recover the edited structure across views. It cannot form a red bicycle, produces an incomplete robotic dinosaur, and misses detailed color and shape changes of the toy loader. Adding Direction LoRA greatly improves edit completion and completes missing semantic content in unseen regions. However, it may inject reference-specific information too strongly, which causes distorted parts or misplaced structures. Direction Guidance further reduces these artifacts by adapting the edit strength to geometric support. It preserves the target-view layout while retaining the desired edit, leading to cleaner boundaries, more accurate part placement, and better cross-view consistency. These results confirm the effectiveness of Direction LoRA and Direction Guidance and their complementary roles in edit generation and propagation control.

\paragraph{Hyperparameter Sensitivity}
Table~\ref{tab:hyperparameter_sensitivity} shows the effects of the guidance scale $s_{\max}$, the direction fusion weight $\beta$, and the LoRA activation step. Setting $s_{\max}=0.5$ attenuates the edit residual in geometrically supported regions, resulting in a lower CLIP-Dir. score of 0.184 and a higher MEt3R score of 0.358. Increasing $s_{\max}$ to 2 improves all metrics, while further increasing it to 3 slightly degrades performance. These results suggest that appropriate guidance amplification in geometrically supported regions is important for both edit fidelity and multi-view consistency. For direction fusion, $\beta=0.75$ improves CLIP-Dir. from 0.176 and 0.188 ($\beta=0.5$ and $\beta=1$, respectively) to 0.196, indicating the complementary benefits of image and text directions. Moreover, activating Direction LoRA at step 15 achieves the lowest MEt3R of 0.332 and the highest Gemini score of 4.53 among the tested activation steps. This suggests that allowing the pretrained editor to establish the target-view structure before introducing the learned semantic direction provides a better balance between edit completion and structural preservation.

\begin{table}[t]
\centering

\caption{
\textbf{Ablation study} of hyperparameter sensitivity.
The best results are highlighted in \textbf{bold}.
``$\uparrow$'' indicates higher is better, while
``$\downarrow$'' indicates lower is better.
}
\label{tab:hyperparameter_sensitivity}

\setlength{\tabcolsep}{3pt}
\renewcommand{\arraystretch}{1.10}

\resizebox{\columnwidth}{!}{%
\begin{tabular}{@{}lcccccc@{}}
\toprule
\textbf{Parameter}
& \textbf{Value}
& \textbf{CLIP-T/I}$\uparrow$
& \textbf{CLIP-Dir.}$\uparrow$
& \textbf{DINO}$\uparrow$
& \textbf{MEt3R}$\downarrow$
& \textbf{Gemini}$\uparrow$ \\
\midrule

$s_{\max}$
& 0.5
& 0.259
& 0.184
& 0.731
& 0.358
& 3.43 \\

& 1
& 0.259
& 0.189
& 0.756
& 0.342
& 4.33 \\

& \textbf{2.0 (default)}
& \textbf{0.261}
& \textbf{0.196}
& \textbf{0.763}
& \textbf{0.332}
& \textbf{4.53} \\

& 3
& 0.260
& 0.195
& 0.758
& 0.339
& 4.30 \\

\midrule

$\beta$
& 0.5
& 0.249
& 0.176
& 0.739
& 0.356
& 3.80 \\

& \textbf{0.75 (default)}
& \textbf{0.261}
& \textbf{0.196}
& \textbf{0.763}
& \textbf{0.332}
& \textbf{4.53} \\

& 1
& 0.259
& 0.188
& 0.759
& 0.345
& 4.10 \\

\midrule

\shortstack[l]{Activation step}
& 0
& 0.259
& 0.195
& 0.762
& 0.340
& 4.07 \\

& \textbf{15 (default)}
& \textbf{0.261}
& \textbf{0.196}
& \textbf{0.763}
& \textbf{0.332}
& \textbf{4.53} \\

& 30
& 0.259
& 0.195
& 0.758
& 0.336
& 4.23 \\

\bottomrule
\end{tabular}%
}

\end{table}

\section{Conclusion}
In this paper, we presented \projecttitle~for single-reference text-guided 3D editing. Our main idea is to decouple semantic edit completion from geometry-aware reference propagation. Cross-View Edit Direction LoRA learns a view-transferable semantic edit residual from fused image and text guidance, without edited target-view ground truth. This helps complete the intended edit in unseen regions. Geometry-Aware Direction Guidance estimates view-dependent geometric support and uses it to control the edit residual. It strengthens reference propagation where correspondence is reliable and limits its strength where geometric support is weak. Experiments show that \projecttitle~improves edit fidelity, structure preservation, and cross-view consistency over existing methods. These results show the value of separating edit completion from reference propagation for controllable 3D editing.

\bibliographystyle{IEEEtran}
\bibliography{tvcg2027}

\vfill

\end{document}


\title{\projecttitle: Learning Transferable Edit Directions with Adaptive Geometric Guidance for 3D Scene Editing \\[0.6em] Supplementary Material}
\maketitle

\supplementarytoc


\section{Overview}
\label{sec:overview}

In this supplementary material, we provide additional technical
details and experimental settings that were omitted from
the main paper due to space constraints:

\begin{itemize}

    \item \textbf{Additional Method Details}
    provide further details on geometry evidence construction and
    guidance sampling
    (Sec.~\ref{sec:method_details}).

    \item \textbf{Additional Experimental Details}
    describe the data construction and experimental settings
    (Sec.~\ref{sec:experimental_details}).
    
\end{itemize}

\section{Additional Method Details}
\label{sec:method_details}

\subsection{Geometry Evidence Construction Details}
\label{sec:geometry_evidence_details}

To compute $Q_i$ introduced in the main paper, we unproject each target-view pixel
$u_i\in\Omega_i$ using $Z_i$ and project the resulting 3D point
onto the reference view at $u_r\in\Omega_r$. Let
$z_{i\rightarrow r}(u_i)$ denote its projected reference depth.
We retain an in-bound, positive-depth correspondence only if

\begin{equation}
\frac{
\left|z_{i\rightarrow r}(u_i)-Z_r(u_r)\right|
}{
Z_r(u_r)
}
\leq\tau_z.
\label{eq:relative_depth_consistency}
\end{equation}

where $Z_r(u_r)$ is the reference-view depth at the projected location
and $\tau_z$ is the relative depth-consistency threshold. The relative depth error serves as a proxy for correspondence confidence, with a lower error indicating higher confidence. Let $M_{i\rightarrow r}(u_i)\in\{0,1\}$ denote
the resulting validity and visibility gate. The transported evidence is

\begin{equation}
Q_i(u_i)
=
M_{i\rightarrow r}(u_i)\,
\mathcal B(E_r,u_r),
\label{eq:transported_reference_evidence}
\end{equation}

where $\mathcal B$ denotes bilinear sampling.

To construct $O_i^{3D}$, we use the target object specified by the
editing task to extract object masks from the source views using
LangSAM~\cite{liu2024grounding,kirillov2023segment}, and aggregate
these masks onto visible Gaussians through the corresponding cameras,
following the multi-view Gaussian mask voting strategy of
DGE~\cite{chen2024dge}:

\begin{equation}
a_g=\frac{w_g}{n_g+\epsilon},
\qquad
m_g=\mathbf{1}[a_g>\tau_G],
\label{eq:gaussian_mask_voting}
\end{equation}

where $w_g$ is the accumulated mask weight, $n_g$ is the number of
valid votes, $\epsilon$ is a small constant for numerical stability,
$\tau_G$ is the Gaussian-selection threshold, and $\mathbf{1}[\cdot]$ is the indicator function. The target-view object support is rendered as

\begin{equation}
O_i^{3D}
=
\operatorname{Render}_i
\left(\{a_gm_g\}_g\right).
\label{eq:target_view_object_support}
\end{equation}

Here, $Q_i$ provides reference-to-target correspondence and
visibility, while $O_i^{3D}$ constrains the evidence to the
cross-view-consistent object support.

\subsection{Diffusion and Guidance Details}
\label{sec:diffusion_guidance_details}

\paragraph{Diffusion for Editing}
Following the pretrained Omni-3DEdit backbone~\cite{chen2026omni}, we perform multi-view editing in the latent space of a variational autoencoder (VAE) using the EDM parameterization~\cite{karras2022elucidating}. Let $\mathcal{E}_{\mathrm{vae}}$ and $\mathcal{D}_{\mathrm{vae}}$ denote the VAE encoder and decoder. The source images $\{I_n^{\mathrm{src}}\}_{n=1}^{N}$ and the edited reference $I_r^{\mathrm{edit}}$ are encoded as
$s=\{s_n\}_{n=1}^{N}$ and $c$, respectively.

Let $x_0=\{x_{0,i}\}_{i\in\mathcal{V}_{\mathrm{tgt}}}$ denote the clean target-view latents. At noise level $\sigma$, the noisy latent is
\[
x_{\sigma,i}
=
x_{0,i}+\sigma\epsilon_i,
\qquad
\epsilon_i\sim\mathcal{N}(0,I).
\]
The denoiser $D_\theta$ takes $x_\sigma$, $s$, $c$, and $\sigma$ as input and predicts $x_0$. Its standard training objective is
\[
\mathcal{L}_{\mathrm{diff}}
=
\mathbb{E}_{\sigma,\epsilon}
\left[
\left\|
D_\theta(x_\sigma;s,c,\sigma)-x_0
\right\|_2^2
\right].
\]

During sampling, let $x^{(k)}$ denote the latent at noise level $\sigma_k$, where
$\sigma_0>\cdots>\sigma_K=0$. For a denoising branch $b$, let $D_{b,i}^k(p)$ denote its clean-latent prediction at location $p$ of target view $i$. The corresponding score satisfies
\[
\nabla_{x_i^{(k)}(p)}
\log p_b(x^{(k)})
\simeq
\frac{
D_{b,i}^k(p)-x_i^{(k)}(p)
}{
\sigma_k^2
}.
\]
Therefore, the difference between two clean-latent predictions represents their difference in the denoising score. This relation motivates the asymmetric guidance formulation below.

\paragraph{Geometry-Aware Direction Guidance}
\label{sec:gadg_sampling}

At denoising step $k$, we evaluate two branches for each target view $i$. The unconditional branch retains the source condition $s$, drops the edited-reference condition $c$, and disables Direction LoRA, producing $D_{u,i}^{0,k}$. The conditional branch uses both $s$ and $c$ and activates Direction LoRA with strength $\gamma_{\mathrm{dir}}(k)$, producing
$D_{e,i,\mathrm{dir}}^{\gamma_{\mathrm{dir}}(k),k}$.

For $p\in\Omega_i^L$, the geometry-aware prediction is
\begin{equation}
\begin{aligned}
D_i^k(p)
=
D_{u,i}^{0,k}(p)
+
S_i(p)
\Big[
&D_{e,i,\mathrm{dir}}^{
\gamma_{\mathrm{dir}}(k),k}(p)
-
D_{u,i}^{0,k}(p)
\Big],
\end{aligned}
\label{eq:gadg_prediction}
\end{equation}
where $S_i(p)$ is the precomputed geometry-aware spatial guidance scale. When $S_i(p)=1$, Eq.~\eqref{eq:gadg_prediction} reduces to standard conditional sampling. Larger values strengthen the edit residual in regions with reliable geometric support.

\begin{algorithm}[t]
\caption{Geometry-Aware Direction Guidance Sampling}
\label{alg:gadg}
\begin{algorithmic}[1]

\REQUIRE Source latents $s$; edited-reference latent $c$;
Direction LoRA updates $\{\Delta W_{\mathrm{dir}}\}$;
geometry scales $\{S_i\}$;
noise schedule $\{\sigma_k\}_{k=0}^{K}$;
activation schedule $\gamma_{\mathrm{dir}}$

\ENSURE Final latent sample $\hat{x}_0$

\STATE Initialize
$x^{(0)}\sim\mathcal{N}(0,\sigma_0^2 I)$

\FOR{$k=0,\ldots,K-1$}

    \STATE
    $\gamma_k\leftarrow\gamma_{\mathrm{dir}}(k)$

    \STATE Compute
    $\{D_{e,i,\mathrm{dir}}^{\gamma_k,k},
    D_{u,i}^{0,k}\}_{i\in\mathcal{V}_{\mathrm{tgt}}}$

    \STATE Form
    $\{D_i^k\}_{i\in\mathcal{V}_{\mathrm{tgt}}}$
    using Eq.~\eqref{eq:gadg_prediction}

    \STATE
    $x^{(k+1)}
    \leftarrow
    \operatorname{Denoise}
    \left(
    x^{(k)},
    \{D_i^k\}_i,
    \sigma_k,
    \sigma_{k+1}
    \right)$

\ENDFOR

\STATE \textbf{return}
$\hat{x}_0=x^{(K)}$

\end{algorithmic}
\end{algorithm}

Direction LoRA is activated only in the conditional branch. Its learned edit direction therefore remains in the conditional--unconditional residual. We set $\gamma_{\mathrm{dir}}(k)=0$ during early high-noise steps and activate it during later low-noise steps. This allows the pretrained editor to establish the target-view structure before introducing the learned semantic change. The detailed sampling algorithm can be seen in Algorithm~\ref{alg:gadg}.

\section{Additional Experimental Details}
\label{sec:experimental_details}

\subsection{Training Data Construction}
\label{sec:training_data}

\begin{figure}[!t]
    \centering
    \includegraphics[width=\columnwidth]{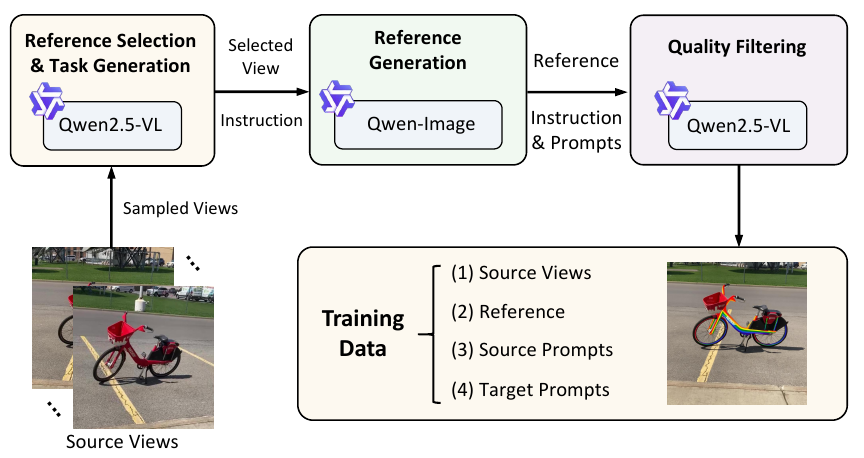}
    \caption{
    \textbf{Training data construction pipeline.}
    The pipeline includes reference selection and task generation,
    edited-reference generation, and quality filtering.
    }
    \label{fig:training_data_pipeline}
\end{figure}

\paragraph{Overview}
We construct a single-reference appearance-editing dataset from
CO3Dv2~\cite{reizenstein2021common}. As illustrated in Fig.~\ref{fig:training_data_pipeline}, the
pipeline consists of reference selection and task generation,
edited-reference generation, and quality verification.
Unlike Omni-3DEdit, which relies on paired source and edited images
across multiple views for training~\cite{chen2026omni}, our
direction-level training requires only one edited reference for each
editing task. All non-reference views remain in their original source
state, and no edited target-view ground truth is constructed.

\begin{figure}[!b]
    \centering
    \includegraphics[width=\columnwidth]
    {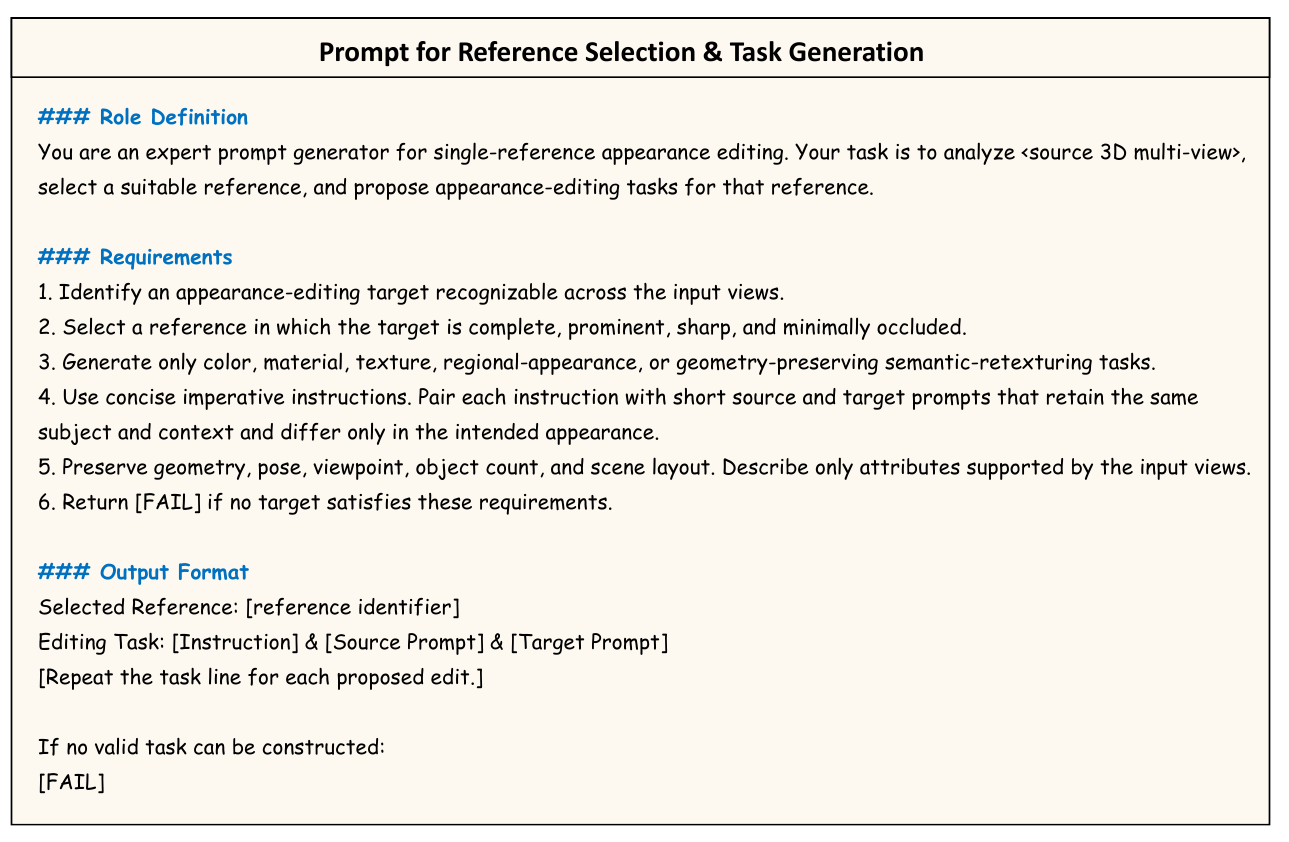}
    \caption{
    \textbf{Prompt for reference selection and task generation.}
    }
    \label{fig:reference_selection_prompt}
\end{figure}

\paragraph{Reference Selection and Task Generation}
For each scene, we sample five valid source views and provide them jointly to Qwen2.5-VL~\cite{bai2025qwen25vltechnicalreport}. The model selects
a reference in which the editable target is complete, prominent, sharp,
and minimally occluded, and generates three geometry-preserving
appearance-editing tasks. Each task contains an editing instruction and
paired source and target prompts that preserve the same subject and
scene context while differing only in the intended appearance.
The complete prompt is shown in
Fig.~\ref{fig:reference_selection_prompt}.

\paragraph{Edited-Reference Generation and Quality Filtering}
For each editing task, the selected source reference and instruction
are passed to Qwen-Image~\cite{wu2025qwen} to generate edited
references. Only the selected reference is edited; all remaining
source views stay unchanged.

\begin{figure}[!t]
    \centering
    \includegraphics[width=\columnwidth]
    {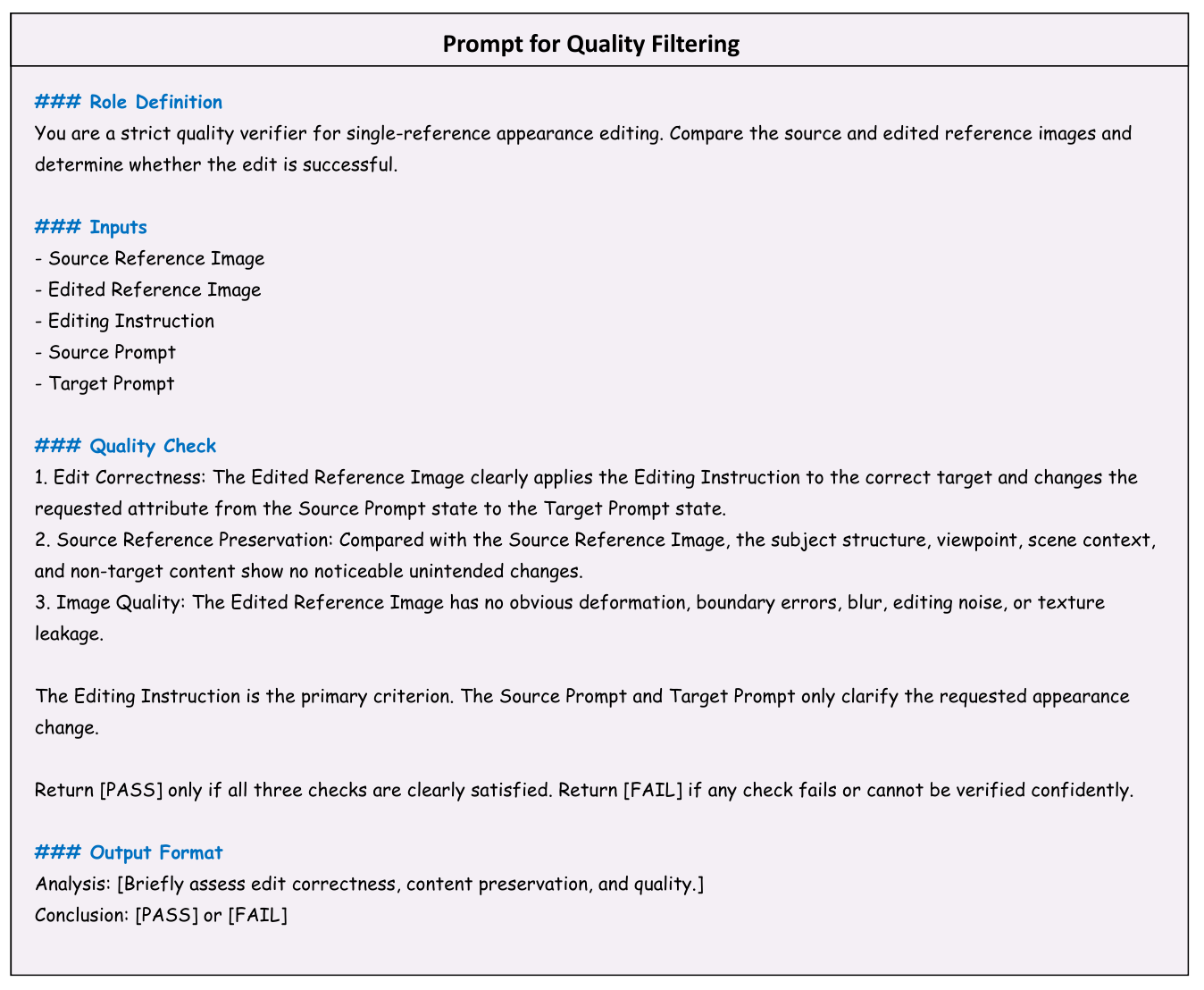}
    \caption{
    \textbf{Prompt for edited-reference quality filtering.}
    }
    \label{fig:quality_verification_prompt}
\end{figure}

The generated results are verified by Qwen2.5-VL using the prompt shown
in Fig.~\ref{fig:quality_verification_prompt}. The verifier assesses
edit correctness, source-content preservation, and image quality.
Only results receiving \texttt{PASS} are retained as training data;
otherwise, the corresponding task is discarded.

Formally, a training sample is represented as
\begin{equation}
\mathcal{S}
=
\left(
\{I_n^{\mathrm{src}}\}_{n=1}^{N},
r,
I_r^{\mathrm{edit}},
t^{\mathrm{src}},
t^{\mathrm{edit}}
\right),
\label{eq:training_sample}
\end{equation}

where $\{I_n^{\mathrm{src}}\}_{n=1}^{N}$ denotes the original
multi-view images, $r$ is the selected reference-view index, and
$I_r^{\mathrm{edit}}$ is the only synthesized edited image.
The source--edited reference pair defines the image-space edit
direction, while $t^{\mathrm{src}}$ and $t^{\mathrm{edit}}$ define
the corresponding text-space direction. For each editing task, only one edited reference is generated, and no
edited images are constructed for the non-reference target views. Following this procedure, the resulting training split contains 48 scenes,
6,780 source images, and 144 editing tasks. Each task contains one
editing instruction, one edited reference, one source prompt
$t^{\mathrm{src}}$, and one target prompt $t^{\mathrm{edit}}$.

\begin{table}[t]
    \centering
    \caption{
    \textbf{Per-scene statistics of the evaluation data.}
    }
    \label{tab:test_scene_statistics}
    \small
    \resizebox{\columnwidth}{!}{%
    \begin{tabular}{@{}lccc@{}}
        \toprule
        \textbf{Scene}
        & \textbf{Source Images}
        & \textbf{Tasks}
        & \textbf{Edited References} \\
        \midrule
        bear        & 96  & 3 & 3 \\
        bicycle     & 194 & 3 & 3 \\
        bonsai      & 292 & 3 & 3 \\
        dinosaur    & 116 & 3 & 3 \\
        face        & 65  & 3 & 3 \\
        fangzhou    & 100 & 3 & 3 \\
        garden      & 185 & 3 & 3 \\
        kitchen     & 279 & 3 & 3 \\
        person      & 350 & 3 & 3 \\
        stone horse & 81  & 3 & 3 \\
        \midrule
        \textbf{Total}
        & \textbf{1,758}
        & \textbf{30}
        & \textbf{30} \\
        \bottomrule
    \end{tabular}%
    }

\end{table}

\subsection{Test Data Details}
\label{sec:test_data}

Following the evaluation setting of
EditSplat~\cite{lee2025editsplat}, the evaluation data contains
10 scenes from IN2N~\cite{haque2023instruct},
Mip-NeRF360~\cite{barron2022mip}, and
BlendedMVS~\cite{yao2020blendedmvs}. Following Omni-3DEdit~\cite{chen2026omni}, one source view is randomly
selected as the reference for each editing task. Each task is associated
with one generation instruction and paired source and target prompts,
and Qwen-Image~\cite{wu2025qwen} is used to generate the edited
reference. The generation instruction is used for reference editing,
while the source and target prompts are used to compute CLIP-T/I and
CLIP-Dir. All compared methods use the same reference, instruction, and
text prompts. Table~\ref{tab:test_task_prompts} lists the three editing instructions
and paired source and target prompts for each scene, while
Table~\ref{tab:test_scene_statistics} summarizes the per-scene
evaluation statistics.

\subsection{Implementation Details}
\label{sec:implementation_details}

\paragraph{Hardware}
All training and evaluation experiments were conducted on a cluster
equipped with six NVIDIA H100 GPUs.

\paragraph{Training Configuration}
We initialize Direction LoRA from the pretrained Omni-3DEdit appearance
editor. Direction LoRA is inserted into the query, key, value, and
output projections of the spatial and cross-view attention layers.
Source-view tokens bypass the LoRA updates, while the edited-reference
condition and denoising target tokens receive them. During training, we freeze the pretrained Omni-3DEdit backbone, the VAE, and the OpenCLIP encoders~\cite{radford2021learning}, and optimize only the Direction-LoRA parameters. The key training settings are summarized in Table~\ref{tab:training_configuration}.

\begin{table}[t]
    \centering
    \caption{
    \textbf{Key configuration for Direction-LoRA training.}
    }
    \label{tab:training_configuration}
    \small
    \renewcommand{\arraystretch}{1.08}
    \begin{tabular}{@{}lp{0.57\columnwidth}@{}}
        \toprule
        \textbf{Setting} & \textbf{Value} \\
        \midrule

        Base editor
        & Omni-3DEdit appearance editor \\

        LoRA rank
        & $r_{\mathrm L}=8$ for input/encoder blocks and
        $r_{\mathrm L}=4$ for middle/output blocks \\

        LoRA scale
        & $\alpha_{\mathrm L}=4$ \\

        Optimizer
        & AdamW with weight decay $0.01$ \\

        Learning rate
        & $1\times10^{-4}$ \\

        Batch size
        & 1 \\

        Training steps
        & 10,000 \\

        Direction fusion weight
        & $\beta=0.75$ \\

        \bottomrule
    \end{tabular}
\end{table}

\paragraph{Evaluation Configuration}
Following prior 3D editing evaluation protocols
~\cite{chen2026omni,wu2024gaussctrl}, we report CLIP-T/I,
CLIP-Dir., and Gemini Score for semantic editing quality. We
additionally report DINO and MEt3R for cross-view appearance and
geometric consistency, respectively
~\cite{oquab2024dinov2,asim2025met3r}.

For target view $i$, CLIP-T/I measures the semantic similarity between
the edited image and the target prompt:
\begin{equation}
\operatorname{CLIP\text{-}T/I}_i
=
\left\langle
\bar f_I(I_i^{\mathrm{edit}}),
\bar f_T(P_{\mathrm{target}})
\right\rangle,
\label{eq:eval_clip_ti}
\end{equation}
where $\bar f_I$ and $\bar f_T$ denote normalized image and text
features. CLIP-Dir. compares the source-to-edited visual change with
the source-to-target textual change:
\begin{equation}
\begin{aligned}
\operatorname{CLIP\text{-}Dir.}_i
=
\Big\langle
&\mathcal{N}\!\left[
\bar f_I(I_i^{\mathrm{edit}})
-
\bar f_I(I_i^{\mathrm{src}})
\right],\\
&\mathcal{N}\!\left[
\bar f_T(P_{\mathrm{target}})
-
\bar f_T(P_{\mathrm{source}})
\right]
\Big\rangle,
\end{aligned}
\label{eq:eval_clip_dir}
\end{equation}
where $\mathcal{N}(\cdot)$ denotes $\ell_2$ normalization.

For a task containing $N$ edited views, DINO is computed as the
average cosine similarity over all unordered view pairs:
\begin{equation}
\operatorname{DINO}
=
\frac{2}{N(N-1)}
\sum_{1\leq i<j\leq N}
\left\langle
\bar f_D(I_i^{\mathrm{edit}}),
\bar f_D(I_j^{\mathrm{edit}})
\right\rangle,
\label{eq:eval_dino}
\end{equation}
where $\bar f_D$ denotes the normalized DINO image feature.

MEt3R Error evaluates geometric consistency over consecutive views in
the original test-camera order:
\begin{equation}
\operatorname{MEt3R\ Error}
=
\frac{1}{N-1}
\sum_{i=1}^{N-1}
\mathcal{E}_{\mathrm{MEt3R}}
\left(
I_i^{\mathrm{edit}},
I_{i+1}^{\mathrm{edit}}
\right).
\label{eq:eval_met3r}
\end{equation}
CLIP-T/I, CLIP-Dir., and DINO are higher-is-better metrics, whereas
MEt3R Error is lower-is-better. For brevity, it is denoted as MEt3R
in the tables.

For Gemini evaluation, we follow the evaluation protocol and evaluator
prompt of Omni-3DEdit~\cite{chen2026omni}. We use
\texttt{gemini-3.1-flash} to assess the source and edited multi-view
results according to the editing instruction, considering Editing
Adherence, Multi-View Consistency, and Image Quality. Each task receives
an integer score $G_q\in\{1,2,3,4,5\}$, and the final score is
\begin{equation}
\operatorname{Gemini}
=
\frac{1}{Q}
\sum_{q=1}^{Q}G_q,
\label{eq:eval_gemini}
\end{equation}
where $Q$ is the total number of evaluation tasks.

At inference time, \projecttitle{} uses 50 denoising steps, with one unconditional prediction and one edited-reference conditional prediction at each step. Direction LoRA is always disabled in the unconditional branch. In the conditional branch, it is disabled during the first 15 steps and activated with strength $0.75$ during the remaining 35 steps by default. The geometry evidence is precomputed once before denoising. We set the maximum geometry-aware guidance scale to $s_{\max}=2$ and the RGB evidence threshold to $\tau_{\Delta}=0.10$ by default.

\newcommand{\threetasks}[3]{%
\begin{minipage}[t]{\linewidth}
\raggedright
\setlength{\parindent}{0pt}
\setlength{\parskip}{0pt}
\textbf{(1)} #1\par
\textbf{(2)} #2\par
\textbf{(3)} #3
\end{minipage}
}

\begin{table*}[t]
    \centering
    \caption{
    \textbf{Editing instructions and paired prompts.}
    Each row lists three editing tasks for one scene.
    }
    \label{tab:test_task_prompts}

    \small
    \setlength{\tabcolsep}{5.5pt}
    \renewcommand{\arraystretch}{1.15}

    \begin{tabular*}{\textwidth}{
        @{\extracolsep{\fill}}
        p{0.08\textwidth}
        p{0.31\textwidth}
        p{0.19\textwidth}
        p{0.33\textwidth}
        @{}
    }
        \toprule
        \textbf{Scene}
        & \textbf{Instruction}
        & \textbf{Source Prompt}
        & \textbf{Target Prompt} \\
        \midrule

        bear
        &
        \threetasks
        {Give the bear statue panda-style black-and-white fur.}
        {Give the bear statue a dark brushed-metal appearance.}
        {Make the scene snowy.}
        &
        \threetasks
        {a stone bear statue}
        {a stone bear statue on a stone pedestal}
        {a stone bear statue}
        &
        \threetasks
        {a panda-style black-and-white bear statue}
        {a dark brushed-metal bear statue on a stone pedestal}
        {a stone bear statue in a snowy scene}
        \\

        bicycle
        &
        \threetasks
        {Paint the white bicycle bright red.}
        {Make the bicycle frame rainbow-colored.}
        {Make the scene snowy.}
        &
        \threetasks
        {a bicycle}
        {a bicycle}
        {a bicycle}
        &
        \threetasks
        {a bright red bicycle}
        {a bicycle with a rainbow-colored frame}
        {a bicycle in a snowy scene}
        \\

        bonsai
        &
        \threetasks
        {Make the bonsai snowy.}
        {Make the bonsai look like paper origami.}
        {Give the scene a pencil-sketch style.}
        &
        \threetasks
        {a flowering bonsai tree in the center}
        {a flowering bonsai tree in the center}
        {a flowering bonsai scene}
        &
        \threetasks
        {a snow-covered bonsai tree in the center}
        {a paper origami bonsai tree in the center}
        {a pencil-sketch-style bonsai scene}
        \\

        dinosaur
        &
        \threetasks
        {Turn the dinosaur into a metallic robot dinosaur.}
        {Dress the dinosaur statue in a black business suit and tie.}
        {Make the scene a snowy winter.}
        &
        \threetasks
        {a dinosaur statue}
        {a dinosaur statue}
        {a dinosaur statue}
        &
        \threetasks
        {a metallic robot dinosaur}
        {a dinosaur statue in a black business suit and tie}
        {a dinosaur statue in a snowy winter scene}
        \\

        face
        &
        \threetasks
        {Give the man clown makeup.}
        {Give the man a Spider-Man-style mask.}
        {Change the gray sweater to a deep blue hoodie.}
        &
        \threetasks
        {a man's natural face}
        {a man's natural face}
        {a man in a gray sweater}
        &
        \threetasks
        {a man's face with clown makeup}
        {a man's face with a Spider-Man-style mask}
        {a man in a deep-blue hoodie}
        \\

        fangzhou
        &
        \threetasks
        {Make only his face look like Hulk.}
        {Give the man Joker-style facial makeup.}
        {Add rainbow-gradient sunglasses to the man.}
        &
        \threetasks
        {a man with a natural face}
        {a man with a natural face}
        {a man without sunglasses}
        &
        \threetasks
        {a man with a Hulk-like green face}
        {a man with Joker-style facial makeup}
        {a man with rainbow-gradient sunglasses}
        \\

        garden
        &
        \threetasks
        {Make the garden autumn.}
        {Give the center plant red foliage and a blue-and-white porcelain pot.}
        {Turn the table into a rainbow table.}
        &
        \threetasks
        {a garden scene}
        {a green center plant in a pot}
        {a garden with a central table}
        &
        \threetasks
        {an autumn garden scene}
        {a red-leaf plant in a blue-and-white porcelain pot}
        {a garden with a rainbow-colored table}
        \\

        kitchen
        &
        \threetasks
        {Repaint the toy loader in vivid rainbow colors.}
        {Make the yellow toy loader look like a wooden toy loader.}
        {Give the toy loader a futuristic robotic appearance.}
        &
        \threetasks
        {a yellow toy loader}
        {a yellow toy loader}
        {a yellow toy loader}
        &
        \threetasks
        {a rainbow-colored toy loader}
        {a wooden toy loader}
        {a futuristic robotic toy loader}
        \\

        person
        &
        \threetasks
        {Give the person a Minecraft-inspired pixel-art surface style.}
        {Make him wear a business suit.}
        {Dress the person in a red-and-gold Iron Man-style armor suit.}
        &
        \threetasks
        {a person}
        {a person in casual clothes}
        {a person in casual clothes}
        &
        \threetasks
        {a person with a Minecraft-inspired pixel-art surface}
        {a person wearing a business suit}
        {a person in a red-and-gold Iron Man-style armor suit}
        \\

        stone horse
        &
        \threetasks
        {Give the stone horse a carved wooden appearance.}
        {Paint black-and-white zebra stripes only on the horse statue.}
        {Make the scene cyberpunk.}
        &
        \threetasks
        {a stone horse statue}
        {a stone horse statue}
        {a stone horse statue}
        &
        \threetasks
        {a carved wooden horse statue}
        {a zebra-striped horse statue}
        {a cyberpunk-style stone horse scene}
        \\

        \bottomrule
    \end{tabular*}

\end{table*}

\bibliographystyle{IEEEtran}
\bibliography{tvcg2027}